\PassOptionsToPackage{table}{xcolor}
\documentclass{fairmeta}

\usepackage{amsmath,amssymb}
\usepackage{amsfonts}
\usepackage{url}
\usepackage{xurl}
\usepackage{booktabs}
\usepackage{xspace}
\usepackage{amsthm}
\usepackage{algorithm}
\usepackage{algpseudocode}
\usepackage{tikz}
\usetikzlibrary{arrows.meta,calc,shapes.geometric,decorations.pathreplacing}

\usepackage{amsmath,amsfonts,bm}

\def\eqref#1{equation~\ref{#1}}

\def\1{\bm{1}}

\DeclareMathAlphabet{\mathsfit}{\encodingdefault}{\sfdefault}{m}{sl}
\SetMathAlphabet{\mathsfit}{bold}{\encodingdefault}{\sfdefault}{bx}{n}

\definecolor{WarmOrange}{HTML}{C9B3E6}
\definecolor{LightWarmOrange}{HTML}{E8DDF4}
\definecolor{meshPurple}{HTML}{6B4FA0}
\definecolor{meshLight}{HTML}{EFE9F8}
\definecolor{algKey}{HTML}{E67E22}
\newcommand{\key}[1]{\textcolor{algKey}{#1}}
\DeclareRobustCommand{\method}{\textsc{Mesh}\xspace}
\hypersetup{
  pdftitle={MESH: Co-Evolving Beliefs and Solutions for Recursively Self-Improving Discovery},
  pdfauthor={Sizhe Tang, Tian Lan}
}

\title{\method: Co-Evolving Beliefs and Solutions\\
for Recursively Self-Improving Discovery}

\author[1]{Sizhe Tang}
\author[1]{Tian Lan}
\affiliation[1]{George Washington University}
\abstract{Language-model agents increasingly automate discovery by iteratively proposing, implementing,
  and evaluating candidate solutions. Each execution consumes part of a limited budget and reveals
  information about the task, and using this information to choose subsequent executions enables
  recursive self-improvement. An evaluation outcome not only measures the quality of a candidate
  but also provides evidence about the hypothesis that motivated it. However, existing tree-search
  agents rely primarily on scores and overlook how outcomes support or challenge the underlying
  hypotheses. To address this limitation, we propose \method, a framework in which candidate
  solutions co-evolve with the explicit beliefs that direct them. At the high level, an agent
  maintains a global belief state of working hypotheses, each specifying a target candidate, a
  mechanism grounded in prior evidence, an intervention, and an expected outcome. At the low level,
  a search process develops candidate solutions. Beliefs compete for the execution budget according
  to the improvements they have produced. Each selected belief directs a bounded sequence of
  executions that iteratively apply and refine its intervention, allowing a promising idea to
  develop beyond a weak initial implementation. The high-level agent periodically revises all
  beliefs jointly based on the shared search history, so that even failed executions can refine,
  retarget, or replace hypotheses across the search. The resulting belief-guided recursive loop
  operates within a single discovery run and is grounded in realized progress rather than the
  agent's self-assessment. Experiments on 19 tasks from MLGym and MLE-bench show that \method
  attains the best score on 17 of them, including all eight MLE-bench competitions, when compared with
  linear, tree-structured, and graph-structured search controllers under the same worker models and
  execution budgets. Further analyses show that belief-directed executions improve the incumbent three
  times as often as score-driven ones, with the gap widening as score-driven search stalls, and that
  freezing the beliefs forfeits up to 59\% of the gain.
}
\authoremails{\email{s.tang1@gwu.edu}}

\begin{document}
\maketitle

\section{Introduction}
  \label{sec:introduction}

  Language-model agents increasingly automate discovery: they iteratively propose, implement, and
  evaluate artifacts such as programs \citep{romeraparedes2024funsearch,novikov2025alphaevolve},
  algorithmic heuristics \citep{zheng2025mctsahd}, and computation pipelines
  \citep{jiang2025aide,chan2024mlebench,nathani2025mlgym,yamada2025aiscientistv2}.
  Each execution consumes part of a finite budget and reveals something about the task. An agent
  then turns this knowledge into better choices of what to execute next and learns more from those
  choices, resulting in recursive self-improvement
  \citep{schmidhuber2007godel}.
  This allows an agent to evolve, for example by updating its code
  \citep{zelikman2024stop,zhang2026dgm}, prompts \citep{agrawal2026gepa}, or design
  \citep{hu2025adas,xiong2026alma}, and to evaluate each update across more tasks.

  \begin{figure}[t]
      \centering
      \input{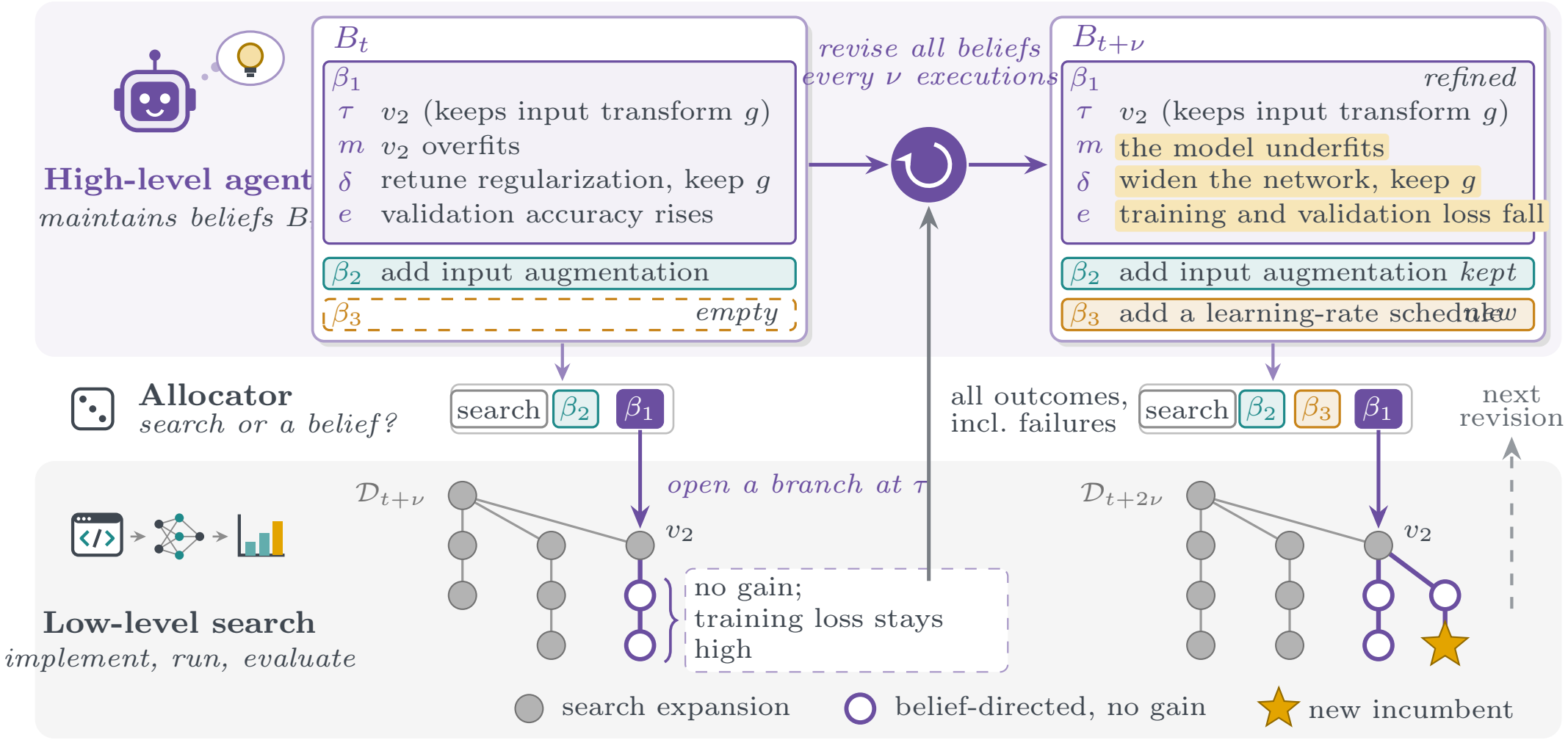}
      \caption{One round of the recursion in \method. The high-level agent's beliefs (top), each with
      a target $\tau$, mechanism $m$, directive $\delta$, and expected outcome $e$, direct the
      low-level search (bottom). Every $\nu$ executions, all outcomes, including the failed branch of
      $\beta_1$, revise the beliefs, and the refined $\beta_1$ then yields a new incumbent.}
      \label{fig:overview}
  \end{figure}

An evaluation outcome serves two roles: it quantifies candidate quality through a score, and it provides evidence about the hypothesis that motivated the candidate. Existing tree-search agents primarily rely on evaluation scores to guide this self-improvement process, for example by selecting which candidates to develop \citep{jiang2025aide,inoue2025wider,toledo2025airesearch,chen2026mars}. They typically overlook how outcomes support or challenge the underlying hypotheses and how this evidence can guide subsequent exploration. A failed execution, for instance, may refute a working hypothesis, expose an implementation limitation, or indicate that an intervention requires further refinement, distinctions that an evaluation score alone does not capture. First, an initial implementation of a promising idea may receive a low score yet benefit from targeted refinement, such as debugging operations that repair program crashes \citep{jiang2025aide,toledo2025airesearch}. Second, evidence from one execution branch or agent, such as a drop in validation accuracy after removing an input transformation, can shape the refinement of candidates and working hypotheses across the broader discovery process.  Cross-branch memory \citep{du2026mlevolve,chen2026mars}, curated pools and trees of ideas and tested hypotheses \citep{yan2026pacevolve,weng2026deepscientist,jin2026arbor}, and evolved search strategies \citep{liu2026evox} provide relevant mechanisms. What remains missing is a controller that allocates the search budget through an explicit belief about the system, which compactly represents the current understanding, working hypotheses, and expected outcomes. Each hypothesis then earns further budget only through demonstrated improvements and is revised as evidence accumulates across the search.

We propose \method, which closes the loop through explicit beliefs about the discovery process, so that candidate solutions co-evolve with the beliefs that direct them (Figure~\ref{fig:overview}). \method operates at two levels. At the high level, an agent maintains a global belief state of working hypotheses, each naming a target candidate in the search history, a mechanism grounded in prior evidence, an intervention, and an expected outcome. At the low level, a search process develops candidates, with workers implementing changes and an evaluator running and scoring them. Beliefs connect the two levels and govern the search. A selected belief directs a bounded sequence of executions that apply and refine its intervention, letting a promising idea develop beyond a weak first implementation, and each belief is pursued according to the improvements it has produced. Periodically, the agent jointly revises its beliefs from the shared search history, so that any outcome, including one that does not improve the incumbent, can refine, retarget, or replace hypotheses across the search.

The result is a belief-guided recursive loop within a single discovery run, in which \method refines its explicit beliefs about the task and uses them to direct the search that produces the next evidence. The recursion is grounded in realized progress rather than the agent's self-assessment. Beliefs earn credit only for the improvements they produce, repeatedly unsuccessful beliefs are retired, and the low-level search keeps expanding candidates that no belief selects.

  We evaluate \method on 19 tasks from MLGym \citep{nathani2025mlgym} and MLE-bench
  \citep{chan2024mlebench} against linear, tree-structured, and graph-structured search controllers
  \citep{karpathy2026autoresearch,kocsis2006bandit,toledo2025airesearch,du2026mlevolve,inoue2025wider}
  under the same workers and execution budgets. \method attains the best score on 17 tasks and raises
  the interquartile mean of normalized scores from 0.445 to 0.463 over the strongest baseline. On
  MLE-bench, belief-directed executions improve the incumbent three times as often as the same search
  without beliefs, a ratio growing from 2.2 in the first half of the budget to 5.4 in the second,
  and 16 of 41 improving branches succeed only after a failed first execution. Removing any module
  forfeits more than 40\% of the gain over the low-level search on some task, and freezing beliefs
  forfeits up to 59\%.

  Our contributions are as follows:
  \begin{itemize}
      \item We propose explicit belief updates driven by discovery search, capturing what a run learns about the task, including from failed executions, as revisable working hypotheses.
      \item We propose \method, which integrates belief updates and search in a unified discovery process: beliefs direct which candidates the search develops and how, while search outcomes revise the beliefs.
      \item We show that \method attains the best score on 17 of 19 MLGym and MLE-bench tasks, and
      that removing any one of its modules forfeits over 40\% of its advantage on some task.
  \end{itemize}

\section{Related Work}
\label{sec:related_work}

\paragraph{Recursive self-improvement.}
Recursive self-improvement refers to systems that improve the mechanisms of their own improvement
\citep{schmidhuber2007godel,min2026tracedance,zhang2026veritas,tang2026meld,tang2026agent,min2026quco}. LLM systems pursue it by rewriting their own code
\citep{zelikman2024stop,zhang2026dgm} or searching over agent designs, prompts, and memory
\citep{hu2025adas,agrawal2026gepa,xiong2026alma}, optimizing performance across many task instances.
EvoX evolves its search strategy with the candidate solutions within a single run
\citep{liu2026evox}. \method instead evolves an explicit model of the task within a run, whose
hypotheses decide which candidate to develop and what to change, and state why.

\paragraph{Search for LLM-driven discovery.}
Tree search structures the reasoning and acting of LLMs \citep{yao2023tree,zhou2024lats}, and learned
policies decide when to expand, branch, or backtrack \citep{li2025pgts}. In discovery, LLM-guided
evolution searches over programs \citep{romeraparedes2024funsearch,novikov2025alphaevolve}, Monte
Carlo tree search over heuristics \citep{zheng2025mctsahd}, and research agents over trees or graphs
of programs and experiments
\citep{jiang2025aide,yamada2025aiscientistv2,toledo2025airesearch,chen2026mars,du2026mlevolve}. Some
controllers adapt the search itself, widening or deepening from scores \citep{inoue2025wider} or
backtracking when progress stalls \citep{yan2026pacevolve}. In \method, explicit hypotheses choose
both the candidate and the change.

\paragraph{Hypotheses and experience.}
Agents reuse experience as context via verbal reflections \citep{shinn2023reflexion, tang2026beyond}, records of
past plans and outcomes \citep{du2026mlevolve,tang2026nonzero,tang2026malinzero}, lessons shared across branches
\citep{chen2026mars}, and rewinds that keep lessons from discarded attempts
\citep{zhuang2026agentrewind}. Closer to \method, some systems manage hypotheses explicitly.
PACEvolve curates a pool of ideas and tested hypotheses \citep{yan2026pacevolve}, Co-Scientist ranks
evolving hypotheses in an Elo tournament \citep{gottweis2026coscientist}, DeepScientist selects
hypotheses by Bayesian optimization over stored findings \citep{weng2026deepscientist}, and
Arbor refines a persistent tree of hypotheses and insights \citep{jin2026arbor}. In
\method, each belief targets any candidate, draws budget from its slot's realized
improvement, receives a bounded multi-step commitment, and is revised jointly with other beliefs.

  \section{Preliminaries}
  \label{sec:preliminaries}

  \subsection{Problem Formulation}
  \label{sec:problem_formulation}

  We consider discovery tasks that fix a space $\mathcal{X}$ of executable artifacts, such as
  programs \citep{romeraparedes2024funsearch}, heuristics \citep{zheng2025mctsahd}, or
  machine-learning pipelines \citep{chan2024mlebench}, and an evaluator $\mathcal{E}$. Evaluating
  $x_v$ returns a score $s_v \in \mathbb{R}$, where higher is better, and diagnostic feedback $f_v$
  such as execution errors or task-specific measurements. An execution is \emph{valid} if the
  artifact runs to completion and is scored, and invalid executions, such as crashes, receive a
  task-defined score. For a budget of $T$ executions, with $V_t$ the candidates evaluated in the
  first $t$, the objective is the expected best score at budget exhaustion,
  \begin{equation}
      J_T = \mathbb{E}[F_T],
      \qquad
      F_t = \max_{v \in V_t} s_v,
      \label{eq:discovery_objective}
  \end{equation}
  where the expectation is taken over generation and evaluation, and $F_t$ is the \emph{incumbent}
  score.

  \subsection{Discovery as Search}
  \label{sec:discovery_as_search}

  Each artifact has a single parent, so the history forms a rooted tree
  $\mathcal{D}_t$ over $V_t$, as in tree-search agents \citep{yao2023tree,zhou2024lats,jiang2025aide}.
  Node $v$ stores $(x_v,s_v,f_v)$, and the root $v_0$ is the evaluated initial artifact, so
  $V_1=\{v_0\}$. Every node remains expandable, and repeated expansion yields alternative revisions
  \citep{inoue2025wider}. A node's score measures the candidate itself, whereas its value for
  Eq.~(\ref{eq:discovery_objective}) lies in its unknown best descendant, so search control must
  decide both which candidate to develop and what change to attempt.

  \subsection{Search Control}
  \label{sec:discovery_management}

  Two LLM workers $\Pi=(\pi_{\mathrm{sci}},\pi_{\mathrm{impl}})$ produce candidates, a
  scientist that proposes a modification and an implementer that realizes it, separating ideation
  from implementation as in research agents \citep{yamada2025aiscientistv2}. At each step, a
  \emph{controller} selects a parent $v \in V_t$, optionally specifies an intervention directive
  $\delta$, and assembles a bounded context $c$ from the task description and history. The
  execution draws $x_u \sim \Pi(\cdot \mid x_v,c,\delta)$, evaluates
  $(s_u,f_u) \leftarrow \mathcal{E}(x_u)$, and adds $u$ to $\mathcal{D}_t$ as a child of $v$. With
  workers and evaluator fixed, methods differ only in the controller. Score-driven
  controllers choose $v$ by score and let the workers decide the change
  \citep{jiang2025aide,inoue2025wider,toledo2025airesearch,chen2026mars}, whereas in \method
  explicit hypotheses choose both $v$ and $\delta$.

\section{\method: Co-Evolving Beliefs and Solutions}
\label{sec:method}

\method reads every outcome twice, as a score that measures the candidate and as evidence that bears
on the beliefs (Figure~\ref{fig:overview} and Algorithm~\ref{alg:mesh}). A high-level agent holds
working hypotheses in a global belief state (Section~\ref{sec:belief_representation}). A selected
belief decides which candidate the workers develop and what change they attempt, and otherwise a
score-driven low-level search chooses the candidate (Section~\ref{sec:belief_experimentation}). All
outcomes revise the beliefs (Section~\ref{sec:belief_evolution}), closing a recursive loop in which
beliefs and solutions co-evolve (Section~\ref{sec:recursive_loop}). Appendix~\ref{app:implementation}
gives the remaining details.

\begin{algorithm}[t]
\caption{\method: Co-Evolving Beliefs and Solutions}
\label{alg:mesh}
\small
\begin{algorithmic}[1]
\Require initial artifact $x_0$; budget $T$; low-level search; workers $\Pi$;
    evaluator $\mathcal{E}$; high-level agent $\mathcal{U}$; \mbox{hyperparameters} $K, L, \nu, \rho,
    N_{\mathrm{retire}}$
\State Evaluate $x_0$ as the root $v_0$; \ $B \gets K$ empty slots; \ $t \gets 1$; \
    $k_{\mathrm{open}} \gets \bot$ \Comment{slot of the open branch}
\While{$t < T$}
    \If{$k_{\mathrm{open}} = \bot$}
        \State \key{Choose $k \in \mathcal{A}_t$ by Thompson sampling}
            \Comment{Eq.~(\ref{eq:belief_allocation})}
        \State \algorithmicif\ $k = 0$ \algorithmicthen\ $v \gets$ parent chosen by the low-level
            search; \ $\delta \gets \emptyset$
        \State \algorithmicelse\ \key{$k_{\mathrm{open}} \gets k$; \ $P \gets (\,)$; \
            $F_{\mathrm{open}} \gets F_t$; \ $v \gets \tau_k$; \ $\delta \gets \delta_k$}
            \Comment{open a branch}
    \Else
        \State $v \gets$ last node of $P$; \ \key{$\delta \gets \delta_{k_{\mathrm{open}}}$}
            \Comment{current directive of the slot}
    \EndIf
    \State $x_u \sim \Pi(\cdot \mid x_v, c, \delta)$; \ $(s_u, f_u) \gets \mathcal{E}(x_u)$
    \If{$k_{\mathrm{open}} = \bot$}
        \State Update the statistics of action $0$ with $r_0 = [s_u - F_t]_+$
            \Comment{Eq.~(\ref{eq:experimental_rewards})}
    \Else
        \State \key{Append $u$ to $P$}
        \If{\key{($u$ is valid and $s_u > F_{\mathrm{open}}$) \textbf{or} $|P| = L$}}
            \State \key{Credit slot $k_{\mathrm{open}}$ with $R(P)$ over $|P|$ executions}
            \State \key{Retire the slot if $S_{k_{\mathrm{open}}}=0$ after $N_{\mathrm{retire}}$ branches;
                \ $k_{\mathrm{open}} \gets \bot$}
        \EndIf
    \EndIf
    \State Add $u$ with its provenance to $\mathcal{D}$ as a child of $v$; \ $t \gets t + 1$
    \State \algorithmicif\ $\nu$ divides $t - 1$ \algorithmicthen\ \key{$B \gets \mathcal{U}(B,
        \mathcal{C}_t)$} \Comment{joint revision, Eq.~(\ref{eq:global_belief_revision})}
\EndWhile
\State \Return $\arg\max_{v \in V_T} s_v$
\end{algorithmic}
\end{algorithm}

\subsection{Beliefs as Working Hypotheses}
\label{sec:belief_representation}

The belief state is the run's explicit account of what it has learned about its task. Each belief is
a working hypothesis $\beta=(\tau,m,\delta,e)$ about how to improve an existing candidate. The target
$\tau$ references a candidate in $\mathcal{D}_t$, the mechanism $m$ is a natural-language
interpretation of recorded observations that cites the candidates supporting it, the directive
$\delta$ specifies an intervention, and the expected outcome $e$ states the change in score or
diagnostic behavior that $\delta$ is predicted to produce. In Figure~\ref{fig:overview}, variants that remove an input transformation $g$ have lost validation
accuracy, so $\beta_1$ targets an earlier candidate $v_2$ that keeps $g$ ($\tau$), hypothesizes that
$v_2$ overfits ($m$), proposes to retune regularization while keeping $g$ ($\delta$), and predicts
that validation accuracy rises ($e$).

The pair $(\tau,\delta)$ determines what the search executes, and $(m,e)$ determines how its outcomes
are read. A score shows whether a candidate improved but not why, whereas an outcome compared with a
stated expectation bears on the mechanism behind it, so each belief-directed execution tests an
explicit prediction. With diagnostic feedback, the test separates three cases that a score
conflates. A crash exposes an implementation limitation, which the rest of the branch addresses. An
outcome that moves toward $e$ without improving the incumbent calls for refining the implementation
within the branch, or $\delta$ at the next revision. An outcome whose diagnostics contradict $e$
refutes $m$, and revision rewrites $m$, retargets the belief, or replaces it.

The global belief state $B_t=(\beta_1,\ldots,\beta_K)$ occupies $K$ persistent slots, with
$\beta_k=(\tau_k,m_k,\delta_k,e_k)$ the belief held in slot $k$. Every node records its provenance,
the slot and belief that produced it, so each outcome is read against the prediction it tested.
Beliefs are formed from a compact summary of the whole history and can target any candidate, so
evidence from one branch can direct executions in another. $\mathcal{D}_t$ records what has been
measured, and $B_t$ what the agent concludes from it.

\subsection{Belief-Directed Search}
\label{sec:belief_experimentation}

A selected belief makes both decisions of search control (Section~\ref{sec:discovery_as_search}).
When no branch is open, the allocator chooses an action from
$\mathcal{A}_t=\{0\}\cup\{k:\text{slot } k\text{ holds a belief}\}$. Action $k\ge 1$ opens a branch
for slot $k$, a sequence of executions starting at $\tau_k$ and following $\delta_k$. Action $0$
delegates one execution to the low-level search, which picks the parent by score without a
directive.

\paragraph{Bounded commitment.}
Judging an intervention by its first implementation undervalues ideas that need refinement. In
Figure~\ref{fig:overview}, the second branch of $\beta_1$ yields no gain in its first execution and
a new incumbent in its second. Each branch therefore spans up to $L$ consecutive executions. The
first develops $\tau_k$, and each later one develops the latest candidate of the branch with its
feedback, so the workers repair or refine the same intervention rather than reimplement it. The
branch closes once a valid candidate exceeds $F_{\mathrm{open}}$, the incumbent score at opening,
and the bound $L$ keeps a failing intervention from consuming the budget. Belief-directed candidates enter the same tree, so the low-level search also builds on them.

\paragraph{Credit.}
A closed branch $P=(v^{(1)},\ldots,v^{(\ell)})$ earns its best improvement over $F_{\mathrm{open}}$
among its valid members $P_{\mathrm{val}}$, and an execution delegated through action $0$ after $t$
executions earns the improvement of its candidate $u$ over $F_t$,
\begin{equation}
    R(P) = \max\!\left(\{0\}\cup\{s_v-F_{\mathrm{open}}:v\in P_{\mathrm{val}}\}\right),
    \qquad
    r_0 = [s_u-F_t]_+ ,
    \label{eq:experimental_rewards}
\end{equation}
where $[y]_+=\max(y,0)$. For each action $k$, the allocator tracks the number $N_k$ of executions
consumed, the number $S_k$ of them that improved the incumbent, and the cumulative improvement
$\Sigma_k$. Since a branch closes at its first improving execution, $S_k/N_k$ is a per-execution
success rate for beliefs and delegation alike. The statistics belong to the slot rather than to its
current belief, so a refined belief inherits the record of the line of investigation it continues,
and the agent cannot reset a poor record by rewording or replacing its hypothesis. Only retirement,
triggered by realized outcomes, clears a record. A slot is retired once it completes
$N_{\mathrm{retire}}$ branches without improvement ($S_k=0$), and the next revision fills it with a
new hypothesis.

\paragraph{Allocation.}
Budget follows realized improvement per execution. We instantiate the allocator with Thompson
sampling over per-execution success rates \citep{thompson1933likelihood}, scaling each sampled rate by
the mean improvement of an improving execution,
\begin{equation}
    k_t = \arg\max_{k\in\mathcal{A}_t}\theta_k\bar r_k,
    \qquad
    \theta_k \sim \operatorname{Beta}(1+S_k,\,1+N_k-S_k),
    \qquad
    \bar r_k = \frac{\rho+\Sigma_k}{1+S_k},
    \label{eq:belief_allocation}
\end{equation}
where the prior improvement $\rho>0$ enters the mean as one pseudo-observation, so $\bar r_k=\rho$
before action $k$ first improves the incumbent. The product $\theta_k\bar r_k$ is a sampled estimate
of the expected improvement per execution, so a branch of $\ell$ executions competes on equal terms
with $\ell$ delegated executions, and delegation is the reference against which every belief earns
its budget. A belief whose branches stop improving the incumbent loses budget to delegation and to
the other beliefs, but its chance of selection decays without vanishing, so a refined hypothesis in
the same slot can recover, as $\beta_1$ does in Figure~\ref{fig:overview}.

\subsection{Evidence-Driven Belief Revision}
\label{sec:belief_evolution}

Credit reads the score of an outcome, and revision reads its evidence. Every $\nu$ executions, the
high-level agent $\mathcal{U}$ revises the belief state,
\begin{equation}
    B_t^{+} = \mathcal{U}\big(B_t^{-},\mathcal{C}_t\big),
    \label{eq:global_belief_revision}
\end{equation}
where $B_t^{-}$ and $B_t^{+}$ are the states before and after revision. The revision context
$\mathcal{C}_t$ summarizes the task, the slot statistics, and the search tree, with each node as a
compact record of its parent, provenance, score, and diagnostic feedback. Slots start empty, so the
first $\nu$ executions after the root are delegated and the first revision forms the initial beliefs
from their outcomes. In a single pass over all $K$ slots, the agent reads each outcome against the
belief that produced it. For each slot, it keeps the belief, refines it by rewriting
$m$, $\delta$, or $e$, retargets it to another candidate, replaces it with a new hypothesis, or drops
it, and it fills empty slots with new hypotheses. Because revision reads the shared history rather
than a single slot's record, an outcome produced under one belief can revise several others,
including their interpretation of earlier executions and their targets elsewhere in the tree. Every
execution, including those that earn no credit, thus enters the evidence for revision.

Figure~\ref{fig:overview} illustrates the two readings of an outcome. The first branch of $\beta_1$
ends without improving the incumbent, so it earns no credit and looks unproductive to a score-only
controller. Read against $e$, it is informative. Validation accuracy does not rise and the training
loss stays high, contradicting overfitting and indicating underfitting. Revision keeps the target
$v_2$, which the earlier evidence about $g$ still supports, rewrites the mechanism as underfitting,
changes the intervention to widening the network, and predicts that both losses fall. The refined
belief then yields a new incumbent.

\subsection{The Belief-Guided Recursive Loop}
\label{sec:recursive_loop}

Belief-directed search and evidence-driven revision close a loop. Let $B_i$ be the belief state
produced by the $i$-th revision and $\mathcal{D}_i$ the history at that point, with $B_0$ the $K$
empty slots and $\mathcal{D}_0=\{v_0\}$. Writing $\mathcal{G}(B_i,\mathcal{D}_i)$ for the next $\nu$
executions, which the allocator distributes between the branches of beliefs in $B_i$ and the
low-level search, the history and the beliefs evolve as
\begin{equation}
    \mathcal{D}_{i+1} = \mathcal{D}_i \cup \mathcal{G}(B_i,\mathcal{D}_i),
    \qquad
    B_{i+1} = \mathcal{U}\big(B_i,\,\mathcal{C}(\mathcal{D}_{i+1})\big),
    \label{eq:recursion}
\end{equation}
where $\mathcal{C}(\cdot)$ builds the revision context, including the slot records, from the history.
Substituting the first equation into the second shows that $B_i$ enters the next revision twice, as
the state being revised and through the evidence it chose to collect. Through this recurrence,
\method improves itself within a single discovery run. Sections~\ref{sec:recursion}
and~\ref{sec:ablations} trace the recursion in individual runs and ablate its modules.

The recursion stays tied to progress because the agent's judgment decides only which hypotheses to
hold, while realized improvement decides how much of the budget each slot receives
(Eqs.~(\ref{eq:experimental_rewards}) and~(\ref{eq:belief_allocation})), and delegation keeps
developing candidates that no belief selects.

\providecommand{\method}{\textsc{Mesh}}
\definecolor{LightWarmOrange}{HTML}{FDEBD8}
\providecommand{\meshwin}[1]{\cellcolor{LightWarmOrange}\textbf{#1}}
\providecommand{\tbd}{--}

\section{Experiments}
\label{sec:experiments}
\suppressfloats[t]%

\definecolor{meshorange}{RGB}{237,125,49}
\newcommand{\best}[1]{\cellcolor{meshorange!55}\textbf{#1}}
\newcommand{\second}[1]{\cellcolor{meshorange!22}#1}

\begin{table}[t]
    \centering
    \caption{Best-attempt test score on 11 MLGym tasks with 16 executions per run, in each
    task's native metric. \emph{Baseline} is MLGym's starter program as measured by our adapter.}
    \label{tab:mlgym-main-results}
    \resizebox{\textwidth}{!}{%
    \begin{tabular}{@{}lcccccccc@{}}
        \toprule
        & & \multicolumn{5}{c}{\textit{Prior work}} &
        \multicolumn{1}{c}{\textit{Ours}} & \\
        \cmidrule(lr){3-7}\cmidrule(lr){8-8}
        \textbf{Task (metric)} & \textbf{Baseline} &
        \textbf{Linear} & \textbf{MCTS} & \textbf{AIRA} & \textbf{MLEvolve} &
        \textbf{AB-MCTS-A} & \textbf{\method} & \textbf{Human Best} \\
        \midrule

        House Prices ($R^2$ $\uparrow$)
        & 0.880 & 0.912 & 0.907 & 0.910 & 0.915 & \second{0.925} & \best{0.928} & 0.990 \\

        House Prices-L1 ($R^2$ $\uparrow$)
        & 0.794 & 0.885 & 0.879 & 0.893 & \second{0.897} & 0.888 & \best{0.901} & 0.990 \\

        CIFAR-10 (acc $\uparrow$)
        & 0.498 & 0.613 & 0.671 & 0.659 & 0.675 & \second{0.678} & \best{0.743} & 0.994 \\

        CIFAR-10-L1 (acc $\uparrow$)
        & 0.392 & 0.463 & 0.677 & 0.694 & 0.721 & \second{0.789} & \best{0.831} & 0.994 \\

        Fashion-MNIST (acc $\uparrow$)
        & 0.848 & 0.883 & 0.895 & 0.892 & 0.913 & \second{0.923} & \best{0.924} & 0.968 \\

        \midrule

        Battle of the Sexes (payoff $\uparrow$)
        & 1.018 & 1.323 & 1.286 & 1.197 & \second{1.407} & \best{1.440} & 1.246 & 1.667 \\

        Prisoner's Dilemma (payoff $\uparrow$)
        & 2.370 & 2.374 & 2.381 & 2.403 & \second{2.419} & 2.371 & \best{2.503} & 3.000 \\

        Colonel Blotto (score $\uparrow$)
        & $-0.245$ & 0.024 & 0.031 & 0.029 & \second{0.034} & 0.033 & \best{0.042} & 0.500 \\

        \midrule

        MountainCar (reward $\uparrow$)
        & 33.72 & 42.13 & 71.24 & 73.53 & 78.12 & \second{81.94} & \best{85.83} & 99.00  \\

        Breakout (reward $\uparrow$)
        & 48.71 & 64.28 & 76.07 & 74.12 & 74.46 & \best{81.04} & \second{80.12} & 100.00 \\

        MetaMaze (reward $\uparrow$)
        & 15.24 & 35.62 & 41.53 & 43.74 & 45.49 & \second{47.37} & \best{50.13} & 52.10 \\

        \bottomrule
    \end{tabular}%
    }
\end{table}

\begin{table}[t]
    \centering
    \caption{Private-test score of the final submission on 8 MLE-bench competitions in each
    competition's metric. \emph{Human Best} is the Kaggle winner and \emph{Baseline} the
    starter program. }
    \label{tab:mlebench-results}
    \resizebox{\textwidth}{!}{%
    \begin{tabular}{@{}lcccccccc@{}}
        \toprule
        & & \multicolumn{5}{c}{\textit{Prior work}} &
        \multicolumn{1}{c}{\textit{Ours}} & \\
        \cmidrule(lr){3-7}\cmidrule(lr){8-8}
        \textbf{Competition} & \textbf{Baseline} &
        \textbf{Linear} & \textbf{MCTS} & \textbf{AIRA} & \textbf{MLEvolve} &
        \textbf{AB-MCTS-A} & \textbf{\method} & \textbf{Human Best} \\
        \midrule
        nomad2018 (RMSLE $\downarrow$)      & 0.120 & 0.071 & 0.061 & 0.063 & 0.059 & \second{0.054} & \best{0.052} & 0.051 \\
        aptos2019 (QWK $\uparrow$)          & 0.000 & 0.167 & 0.181 & 0.180 & 0.188 & \second{0.192} & \best{0.297} & 0.936 \\
        jigsaw-toxic (AUC $\uparrow$)       & 0.604 & 0.738 & 0.732 & 0.735 & \second{0.745} & 0.727 & \best{0.747} & 0.989 \\
        plant-pathology (AUC $\uparrow$)    & 0.537 & 0.557 & 0.560 & 0.563 & 0.575 & \second{0.576} & \best{0.591} & 0.984 \\
        kuzushiji (F1 $\uparrow$)           & 0.021 & 0.187 & \second{0.202} & 0.200 & 0.198 & 0.185 & \best{0.208} & 0.950 \\
        vesuvius (F$_{0.5}$ $\uparrow$)     & 0.165 & \second{0.205} & 0.200 & 0.192 & 0.195 & 0.202 & \best{0.215} & 0.831 \\
        champs (norm.\ LMAE $\uparrow$) & 0.000 & 0.089 & 0.102 & 0.108 & 0.110 & \second{0.112} & \best{0.114} & 1.000 \\
        spaceship-titanic (acc $\uparrow$)  & 0.503 & 0.803 & 0.807 & 0.810 & 0.815 & \second{0.818} & \best{0.819} & 0.828 \\
        \bottomrule
    \end{tabular}%
    }
    
\end{table}

\begin{table}[t]
    \centering
   \caption{Median, interquartile mean (IQM), mean, and optimality gap~\citep{agarwal2021rliable} of
per-task normalized scores, on which the starter program scores 0 and the human best scores 1.}
    \label{tab:aggregate}
    \setlength{\tabcolsep}{3.5pt}%
    \resizebox{\textwidth}{!}{%
    \begin{tabular}{@{}lcccccccccccc}
        \toprule
        & \multicolumn{4}{c}{\textit{All (19 tasks)}}
        & \multicolumn{4}{c}{\textit{MLGym (11)}}
        & \multicolumn{4}{c}{\textit{MLE-bench (8)}} \\
        \cmidrule(lr){2-5}\cmidrule(lr){6-9}\cmidrule(lr){10-13}
        \textbf{Method}
        & \textbf{Median} & \textbf{IQM} & \textbf{Mean} & \textbf{Opt.\ Gap}$\downarrow$
        & \textbf{Median} & \textbf{IQM} & \textbf{Mean} & \textbf{Opt.\ Gap}$\downarrow$
        & \textbf{Median} & \textbf{IQM} & \textbf{Mean} & \textbf{Opt.\ Gap}$\downarrow$ \\
        \midrule
        Linear
          & 0.291 & 0.263 & 0.303 & 0.697
          & 0.292 & 0.296 & 0.293 & 0.707
          & 0.179 & 0.199 & 0.317 & 0.683 \\
        MCTS
          & 0.370 & 0.357 & 0.381 & 0.619
          & 0.413 & 0.423 & 0.410 & 0.590
          & 0.194 & 0.206 & 0.340 & 0.660 \\
        AIRA
          & 0.340 & 0.349 & 0.381 & 0.619
          & 0.368 & 0.405 & 0.413 & 0.587
          & 0.192 & 0.208 & 0.338 & 0.662 \\
        MLEvolve
          & 0.374 & 0.411 & 0.431 & 0.569
          & 0.526 & 0.492 & 0.486 & 0.514
          & \second{0.196} & \second{0.217} & 0.355 & 0.645 \\
        AB-MCTS-A
          & \second{0.409} & \second{0.445} & \second{0.457} & \second{0.543}
          & \best{0.625} & \second{0.547} & \second{0.527} & \second{0.473}
          & 0.191 & 0.203 & \second{0.360} & \second{0.640} \\
        \midrule
        \method
          & \best{0.436} & \best{0.463} & \best{0.490} & \best{0.510}
          & \second{0.546} & \best{0.548} & \best{0.559} & \best{0.441}
          & \best{0.259} & \best{0.253} & \best{0.395} & \best{0.605} \\
        \bottomrule
    \end{tabular}%
    }
\end{table}

We ask whether \method outperforms existing search controllers under matched execution budgets
(Section~\ref{sec:results}), how the recursion between beliefs and search produces its gains
(Section~\ref{sec:recursion}), and whether each module contributes (Section~\ref{sec:ablations}).

\subsection{Experimental Setup}
\label{sec:experiment-setup}

\paragraph{Tasks and models.}
We evaluate on 11 MLGym tasks~\citep{nathani2025mlgym} spanning regression, vision, game theory, and
reinforcement learning, and 8 Kaggle competitions from MLE-bench~\citep{chan2024mlebench}. Each task
supplies an evaluator and a starter program that roots every search tree. All methods share frozen
workers, \texttt{gpt-5-mini}~\citep{openai2025gpt5} on MLGym and \mbox{Claude
Sonnet~5}~\citep{anthropic2026sonnet5} on MLE-bench, and an annotator, so only the controller differs.

\paragraph{Baselines.}
We compare against controllers of each search structure. \textbf{Linear}~\citep{karpathy2026autoresearch}
hill-climbs along a single trajectory, \textbf{MCTS}~\citep{kocsis2006bandit} applies UCT over the
observed scores with a fixed branching factor, \textbf{AIRA}~\citep{toledo2025airesearch} routes
crashed programs to a debugging operator, \textbf{MLEvolve}~\citep{du2026mlevolve} extends the tree to
a graph with cross-branch references and a retrospective memory, and
\textbf{AB-MCTS-A}~\citep{inoue2025wider} Thompson-samples between widening and deepening at every
node. \method delegates executions to AB-MCTS-A and shares its tree, workers, and prompts, so their
comparison isolates belief-directed control.

\paragraph{Evaluation.}
Each method receives 16 executions per run on MLGym and 40 to 50 on MLE-bench, and
Tables~\ref{tab:mlgym-main-results} and~\ref{tab:mlebench-results} report means over three seeds.
Following each benchmark's protocol, we report the best test score within the budget on MLGym, its
Best Attempt metric, and the private-test score of the best-validation candidate on MLE-bench. For
aggregation, we normalize each score as
$z=\operatorname{clip}_{[0,1]}\big((\tilde s-\tilde s_0)/(\tilde s_{\mathrm{human}}-\tilde s_0)\big)$
between the starter program and the human best (the published state of the art on MLGym and the
Kaggle winner on MLE-bench), with all scores oriented so that higher is better, and report the
median, interquartile mean (IQM), mean, and optimality gap~\citep{agarwal2021rliable}. Orange marks
the best automated method in every table and light orange the second best in
Tables~\ref{tab:mlgym-main-results} to~\ref{tab:aggregate}. 
\subsection{Main Results}
\label{sec:results}

\paragraph{\method outperforms every search structure.}
\method attains the best score on 17 of the 19 tasks, including all eight MLE-bench competitions
(Tables~\ref{tab:mlgym-main-results} and~\ref{tab:mlebench-results}), with a mean rank of 1.26
against 2.74 for AB-MCTS-A, and the best aggregate on every metric over all tasks and over MLE-bench
(Table~\ref{tab:aggregate}). Against AB-MCTS-A, belief-directed control raises the IQM from 0.445 to
0.463 overall and from 0.203 to 0.253 on MLE-bench. The two exceptions are Breakout, by 0.9 points,
and Battle of the Sexes, whose opponent copies the row player's first move, so scores alone lead
AB-MCTS-A to the optimal payoff of 1.440.

\paragraph{Search structure does not move the plateau.}
The largest gains, on Prisoner's Dilemma, CIFAR-10, and aptos2019, arise where the strongest
score-driven controllers stall at a common level. On aptos2019, the five baselines reach a QWK of
0.167 to 0.192 against 0.297 for \method, and across MLE-bench their median normalized scores span
only 0.179 to 0.196 against 0.259. Changing the structure changes which baseline leads, AB-MCTS-A on
13 tasks and MLEvolve on four, but not this level. Nor is \method bounded by its low-level search.
AB-MCTS-A is the weakest baseline on Prisoner's Dilemma, jigsaw-toxic, and kuzushiji, where \method
is the strongest method. The bottleneck is what directs the search, not its structure.

\begin{figure}[t]
    \centering
    \includegraphics[width=\textwidth]{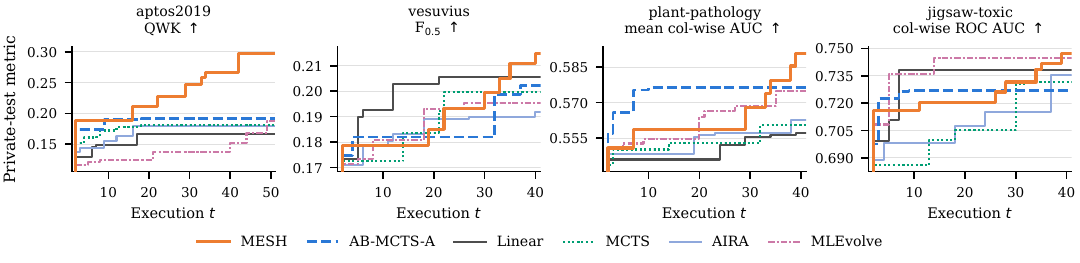}
    \caption{Incumbent score over the budget on four MLE-bench competitions, mean of three seeds.}
    \label{fig:dynamics}
\end{figure}

\begin{figure}[t]
    \centering
    \includegraphics[width=\textwidth]{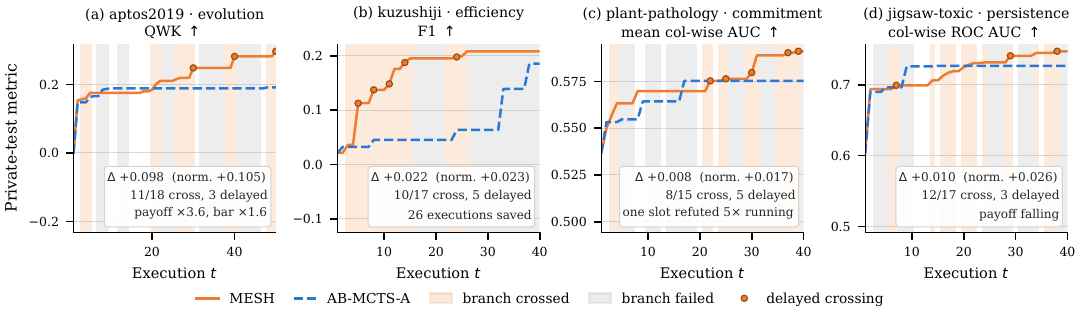}
    \caption{Incumbent score on four MLE-bench runs, with a shared seed for \method and AB-MCTS-A.
    Orange and grey bands mark belief-directed
    branches that do and do not beat $F_{\mathrm{open}}$, gaps mark delegated executions, and circles
    mark gains after a branch's first step.}
    \label{fig:case_study}
\end{figure}

\subsection{How the Recursion Improves the Search}
\label{sec:recursion}

\paragraph{The advantage of \method builds up over the run.}
In Figure~\ref{fig:dynamics}, score-driven controllers make most of their progress early, and
AB-MCTS-A stops improving by execution 18 on three competitions. \method makes 76\% of its progress
in the second half of the budget, against at most 48\% for any baseline, and overtakes the strongest
baseline after the midpoint on three competitions.

\paragraph{Beliefs earn most of the budget and succeed three times as often.}
Figure~\ref{fig:case_study} isolates the high-level agent by comparing \method with AB-MCTS-A under a
shared seed. Belief-directed branches receive 139 of the 166 executions, and beyond the first
execution 29.5\% of them improve the incumbent, against 9.9\% for AB-MCTS-A and 8.7\% for the
executions \method delegates, despite a higher incumbent to beat. They produce at least 84\% of the
incumbent's subsequent rise in every run.

\paragraph{Commitment turns failed first attempts into gains.}
The first execution of a branch beats $F_{\mathrm{open}}$ in 25 of 67 branches. After it fails, later
executions still succeed 22\% of the time, more than twice the rate of AB-MCTS-A, and yield 16 of the
41 improving branches, so refining a weak first implementation outperforms returning the execution
to score-driven search.

\paragraph{Revision sustains progress after score-driven search stalls.}
Relative to AB-MCTS-A, belief-directed executions succeed 2.2 times as often in the first half of the
budget and 5.4 times as often in the second. Each revision reads the evidence that earlier beliefs
chose to collect (Eq.~(\ref{eq:recursion})). On aptos2019, the last three improving branches gain 3.6
times as much as the first three against an incumbent 1.6 times higher, and the largest gain follows
seven consecutive revisions that each record a refuted hypothesis. Freezing the beliefs forfeits much
of this gain (Section~\ref{sec:ablations}).

\subsection{Ablations}
\label{sec:ablations}

\begin{table}[t]
    \centering
    \caption{Ablation on MLGym. $-$Representation drops $m$ and $e$, $-$Commitment sets $L=1$, and
    $-$Evolution freezes beliefs after the fifth execution. Scores are mapped to $[0,1]$ by each task's
    range.}
    \label{tab:ablation}
    \footnotesize%
    \begin{tabular}{@{}lccccc}
        \toprule
        \textbf{Task} & \textbf{AB-MCTS-A} &
        \textbf{\method} & \textbf{$-$Representation} & \textbf{$-$Commitment} & \textbf{$-$Evolution} \\
        \midrule
        Battle of the Sexes & 0.7197 & \best{0.7222} & 0.7203 & 0.7214 & 0.7209 \\
        Colonel Blotto      & 0.5183 & \best{0.6253} & 0.6018 & 0.6251 & 0.5620 \\
        CIFAR-10-L1         & 0.7693 & \best{0.8292} & 0.7968 & 0.8037 & 0.8098 \\
        \bottomrule
    \end{tabular}
\end{table}

\paragraph{Each module matters where the task needs it.}
In Table~\ref{tab:ablation}, the full method scores highest on every task, and removing any module
forfeits more than 40\% of its gain over AB-MCTS-A on some task. Which module matters depends on how
an idea is tested. On Colonel Blotto, where the first implementation of a strategy already tests it,
setting $L=1$ costs 0.2\% of the gain, dropping $m$ and $e$ costs 22\%, and freezing the beliefs after
the fifth execution costs 59\%. On CIFAR-10-L1, where pipeline changes need repair and tuning across
executions, these ablations cost 43\%, 54\%, and 32\%. Battle of the Sexes, with all arms within
0.003, does not separate the modules.

\section{Conclusion}
\label{sec:conclusion}

Each execution in a discovery run yields a score for the candidate and evidence about the hypothesis
behind it. Score-driven controllers read only the score, whereas \method reads both and lets
candidate solutions co-evolve with explicit beliefs about the task. Beliefs decide which candidates
the search develops and how, bounded commitment carries multi-step interventions through, and every
outcome, including failed executions, revises the beliefs. With budget tied to measured improvement,
this recursion lets the run improve its own search as evidence accumulates. On 19 MLGym and MLE-bench
tasks, \method attains the best score on 17 and moves past the plateau where score-driven
controllers of every structure stall. Belief-directed executions succeed three times as often as
score-driven ones, and removing mechanism-level hypotheses, commitment, or revision forfeits 43\% to
59\% of the advantage on the task where each matters most. Belief quality depends on the underlying
language model, and expected outcomes are qualitative rather than calibrated. Extending the
recursion across runs, tasks, and domains is a natural next step.

\FloatBarrier

\bibliographystyle{assets/plainnat}
\bibliography{ref}

@incollection{schmidhuber2007godel,
  author    = {Schmidhuber, J{\"u}rgen},
  title     = {{G}{\"o}del Machines: Fully Self-Referential Optimal Universal Self-Improvers},
  booktitle = {Artificial General Intelligence},
  editor    = {Goertzel, Ben and Pennachin, Cassio},
  series    = {Cognitive Technologies},
  pages     = {199--226},
  publisher = {Springer},
  address   = {Berlin, Heidelberg},
  year      = {2007},
  doi       = {10.1007/978-3-540-68677-4_7}
}

@inproceedings{hu2025adas,
  author    = {Hu, Shengran and Lu, Cong and Clune, Jeff},
  title     = {Automated Design of Agentic Systems},
  booktitle = {International Conference on Learning Representations},
  pages     = {21344--21377},
  year      = {2025},
  url       = {https://openreview.net/forum?id=t9U3LW7JVX}
}

@inproceedings{zhang2026dgm,
  author    = {Zhang, Jenny and Hu, Shengran and Lu, Cong and Lange, Robert Tjarko and Clune, Jeff},
  title     = {{Darwin G{\"o}del Machine}: Open-Ended Evolution of Self-Improving Agents},
  booktitle = {International Conference on Learning Representations},
  pages     = {104223--104294},
  year      = {2026},
  url       = {https://openreview.net/forum?id=pUpzQZTvGY}
}

@inproceedings{agrawal2026gepa,
  author    = {Agrawal, Lakshya A. and Tan, Shangyin and Soylu, Dilara and Ziems, Noah and Khare, Rishi and Opsahl-Ong, Krista and Singhvi, Arnav and Shandilya, Herumb and Ryan, Michael J. and Jiang, Meng and Potts, Christopher and Sen, Koushik and Dimakis, Alex and Stoica, Ion and Klein, Dan and Zaharia, Matei and Khattab, Omar},
  title     = {{GEPA}: Reflective Prompt Evolution Can Outperform Reinforcement Learning},
  booktitle = {International Conference on Learning Representations},
  pages     = {8479--8565},
  year      = {2026},
  url       = {https://openreview.net/forum?id=RQm2KQTM5r}
}

@article{xiong2026alma,
  author  = {Xiong, Yiming and Hu, Shengran and Clune, Jeff},
  title   = {Learning to Continually Learn via Meta-learning Agentic Memory Designs},
  journal = {arXiv preprint arXiv:2602.07755},
  year    = {2026},
  doi     = {10.48550/arXiv.2602.07755}
}

@inproceedings{yao2023tree,
  author    = {Yao, Shunyu and Yu, Dian and Zhao, Jeffrey and Shafran, Izhak and Griffiths, Thomas L. and Cao, Yuan and Narasimhan, Karthik},
  title     = {{Tree of Thoughts}: Deliberate Problem Solving with Large Language Models},
  booktitle = {Advances in Neural Information Processing Systems},
  volume    = {36},
  pages     = {11809--11822},
  year      = {2023},
  url       = {https://proceedings.neurips.cc/paper_files/paper/2023/hash/271db9922b8d1f4dd7aaef84ed5ac703-Abstract-Conference.html}
}

@inproceedings{zhou2024lats,
  author    = {Zhou, Andy and Yan, Kai and Shlapentokh-Rothman, Michal and Wang, Haohan and Wang, Yu-Xiong},
  title     = {Language Agent Tree Search Unifies Reasoning, Acting, and Planning in Language Models},
  booktitle = {Proceedings of the 41st International Conference on Machine Learning},
  series    = {Proceedings of Machine Learning Research},
  volume    = {235},
  pages     = {62138--62160},
  publisher = {PMLR},
  year      = {2024},
  url       = {https://proceedings.mlr.press/v235/zhou24r.html}
}

@inproceedings{li2025pgts,
  author    = {Li, Yang},
  title     = {Policy Guided Tree Search for Enhanced {LLM} Reasoning},
  booktitle = {Proceedings of the 42nd International Conference on Machine Learning},
  series    = {Proceedings of Machine Learning Research},
  volume    = {267},
  pages     = {35710--35730},
  publisher = {PMLR},
  year      = {2025},
  url       = {https://proceedings.mlr.press/v267/li25bv.html}
}

@article{yan2026pacevolve,
  author  = {Yan, Minghao and Peng, Bo and Coleman, Benjamin and Chen, Ziqi and Xie, Zhouhang and Chen, Shuo and He, Zhankui and Sachdeva, Noveen and Ye, Isabella and Wang, Weili and Wang, Chi and Chi, Ed H. and Pereira, Fernando and Kang, Wang-Cheng and Cheng, Derek Zhiyuan and Wang, Beidou},
  title   = {{PACEvolve}: Enabling Progress-Aware Consistent Evolution},
  journal = {arXiv preprint arXiv:2601.10657},
  year    = {2026},
  doi     = {10.48550/arXiv.2601.10657}
}

@inproceedings{zheng2025mctsahd,
  author    = {Zheng, Zhi and Xie, Zhuoliang and Wang, Zhenkun and Hooi, Bryan},
  title     = {{M}onte {C}arlo Tree Search for Comprehensive Exploration in {LLM}-Based Automatic Heuristic Design},
  booktitle = {Proceedings of the 42nd International Conference on Machine Learning},
  series    = {Proceedings of Machine Learning Research},
  volume    = {267},
  pages     = {78338--78373},
  publisher = {PMLR},
  year      = {2025},
  url       = {https://proceedings.mlr.press/v267/zheng25o.html}
}

@inproceedings{liu2026evox,
  author    = {Liu, Shu and Agarwal, Shubham and Maheswaran, Monishwaran and Cemri, Mert and Mang, Qiuyang and Li, Zhifei and Naren, Ashwin and Boneh, Ethan and Cheng, Audrey and Du, Alexander and Pan, Melissa Z. and Keutzer, Kurt and Cheung, Alvin and Sen, Koushik and Dimakis, Alexandros G. and Zaharia, Matei and Stoica, Ion},
  title     = {{EvoX}: Meta-Evolution for Automated Discovery},
  booktitle = {Conference on Language Modeling},
  year      = {2026},
  url       = {https://colm.cc/virtual/2026/poster/1849}
}

@inproceedings{shinn2023reflexion,
  author    = {Shinn, Noah and Cassano, Federico and Gopinath, Ashwin and Narasimhan, Karthik and Yao, Shunyu},
  title     = {Reflexion: Language Agents with Verbal Reinforcement Learning},
  booktitle = {Advances in Neural Information Processing Systems},
  volume    = {36},
  pages     = {8634--8652},
  year      = {2023},
  url       = {https://proceedings.neurips.cc/paper_files/paper/2023/hash/1b44b878bb782e6954cd888628510e90-Abstract-Conference.html}
}

@article{zhuang2026agentrewind,
  author  = {Zhuang, Yu and Chen, Kefei and Duan, Yitong and Zheng, Shuxin and Li, Jian and Zhang, Xu-Yao},
  title   = {{AgentRewind}: Recoverable Execution for Long-Horizon {LLM} Agents},
  journal = {arXiv preprint arXiv:2608.14380},
  year    = {2026},
  doi     = {10.48550/arXiv.2608.14380}
}

@inproceedings{nathani2025mlgym,
  author    = {Nathani, Deepak and Madaan, Lovish and Roberts, Nicholas and Bashlykov, Nikolay and Menon, Ajay and Moens, Vincent and Plekhanov, Mikhail and Budhiraja, Amar and Magka, Despoina and Vorotilov, Vladislav and Chaurasia, Gaurav and Hupkes, Dieuwke and Cabral, Ricardo Silveira and Shavrina, Tatiana and Foerster, Jakob Nicolaus and Bachrach, Yoram and Wang, William Yang and Raileanu, Roberta},
  title     = {{MLGym}: A New Framework and Benchmark for Advancing {AI} Research Agents},
  booktitle = {Conference on Language Modeling},
  year      = {2025},
  url       = {https://openreview.net/forum?id=ryTr83DxRq}
}

@inproceedings{chan2024mlebench,
  author    = {Chan, Jun Shern and Chowdhury, Neil and Jaffe, Oliver and Aung, James and Sherburn, Dane and Mays, Evan and Starace, Giulio and Liu, Kevin and Maksin, Leon and Patwardhan, Tejal and Madry, Aleksander and Weng, Lilian},
  title     = {{MLE}-bench: Evaluating Machine Learning Agents on Machine Learning Engineering},
  booktitle = {International Conference on Learning Representations},
  pages     = {50466--50494},
  year      = {2025},
  url       = {https://openreview.net/forum?id=6s5uXNWGIh}
}

@inproceedings{inoue2025wider,
  author    = {Inoue, Yuichi and Misaki, Kou and Imajuku, Yuki and Kuroki, So and Nakamura, Taishi and Akiba, Takuya},
  title     = {Wider or Deeper? {S}caling {LLM} Inference-Time Compute with Adaptive Branching Tree Search},
  booktitle = {Advances in Neural Information Processing Systems},
  volume    = {38},
  pages     = {35448--35484},
  year      = {2025},
  url       = {https://openreview.net/forum?id=jAsr5GHt3P}
}

@misc{karpathy2026autoresearch,
  author       = {Karpathy, Andrej},
  title        = {autoresearch: {AI} agents running research on single-{GPU} nanochat training automatically},
  howpublished = {GitHub repository},
  year         = {2026},
  url          = {https://github.com/karpathy/autoresearch}
}

@inproceedings{toledo2025airesearch,
  author    = {Toledo, Edan and Hambardzumyan, Karen and Josifoski, Martin and Hazra, Rishi and Baldwin, Nicolas and Audran-Reiss, Alexis and Kuchnik, Michael and Magka, Despoina and Jiang, Minqi and Lupidi, Alisia Maria and Lupu, Andrei and Raileanu, Roberta and Shavrina, Tatiana and Niu, Kelvin and Gagnon-Audet, Jean-Christophe and Shvartsman, Michael and Sodhani, Shagun and Miller, Alexander H. and Charnalia, Abhishek and Dunfield, Derek and Wu, Carole-Jean and Stenetorp, Pontus and Cancedda, Nicola and Foerster, Jakob Nicolaus and Bachrach, Yoram},
  title     = {{AI} Research Agents for Machine Learning: Search, Exploration, and Generalization in {MLE}-bench},
  booktitle = {Advances in Neural Information Processing Systems},
  volume    = {38},
  pages     = {35309--35348},
  year      = {2025},
  url       = {https://openreview.net/forum?id=RwfrdKSgCE}
}

@article{du2026mlevolve,
  author  = {Du, Shangheng and Yan, Xiangchao and Shi, Jinxin and Cao, Zongsheng and Feng, Shiyang and Liang, Zichen and Sun, Boyuan and Peng, Tianshuo and Zhou, Yifan and Li, Xin and Zhou, Jie and He, Liang and Zhang, Bo and Bai, Lei},
  title   = {{MLEvolve}: A Self-Evolving Framework for Automated Machine Learning Algorithm Discovery},
  journal = {arXiv preprint arXiv:2606.06473},
  year    = {2026},
  doi     = {10.48550/arXiv.2606.06473}
}

@inproceedings{agarwal2021rliable,
  author    = {Agarwal, Rishabh and Schwarzer, Max and Castro, Pablo Samuel and Courville, Aaron C. and Bellemare, Marc},
  title     = {Deep Reinforcement Learning at the Edge of the Statistical Precipice},
  booktitle = {Advances in Neural Information Processing Systems},
  volume    = {34},
  pages     = {29304--29320},
  year      = {2021},
  url       = {https://proceedings.neurips.cc/paper/2021/hash/f514cec81cb148559cf475e7426eed5e-Abstract.html}
}

@article{thompson1933likelihood,
  author  = {Thompson, William R.},
  title   = {On the Likelihood that One Unknown Probability Exceeds Another in View of the Evidence of Two Samples},
  journal = {Biometrika},
  volume  = {25},
  number  = {3--4},
  pages   = {285--294},
  year    = {1933},
  doi     = {10.1093/biomet/25.3-4.285}
}

@inproceedings{kocsis2006bandit,
  author    = {Kocsis, Levente and Szepesv{\'a}ri, Csaba},
  title     = {Bandit Based {Monte-Carlo} Planning},
  booktitle = {Machine Learning: {ECML} 2006},
  series    = {Lecture Notes in Computer Science},
  volume    = {4212},
  pages     = {282--293},
  publisher = {Springer},
  address   = {Berlin, Heidelberg},
  year      = {2006},
  doi       = {10.1007/11871842_29}
}

@misc{openai2025gpt5,
  author = {{OpenAI}},
  title  = {{GPT-5} System Card},
  year   = {2025},
  url    = {https://cdn.openai.com/gpt-5-system-card.pdf}
}

@misc{anthropic2026sonnet5,
  author = {{Anthropic}},
  title  = {System Card: {Claude Sonnet 5}},
  year   = {2026},
  url    = {https://www.anthropic.com/claude-sonnet-5-system-card}
}

@article{gottweis2026coscientist,
  author  = {Gottweis, Juraj and Weng, Wei-Hung and Daryin, Alexander and Tu, Tao and Sirkovic, Petar and Myaskovsky, Artiom and Glowaty, Grzegorz and Weissenberger, Felix and Orlandi, Alessio and Popovici, Dan and Palepu, Anil and Rong, Keran and Tanno, Ryutaro and Saab, Khaled and Zhang, Fan and Blum, Jacob and Carroll, Andrew and Kulkarni, Kavita and Toma{\v{s}}ev, Nenad and Zverinski, Dina and Rendulic, Ivor and Vedadi, Elahe and Hasler, Florian and Rimanic, Luka and Boia, Marina and Budiselic, Ivan and Feinstein, Ben and Bellaiche, Mathias and Sheffer, Tom and Freyberg, Jan and Ratcliff, Jeremy and Bertolli, Ottavia and Chou, Katherine and Hassidim, Avinatan and Gokturk, Burak and Vahdat, Amin and Guan, Yuan and Dhillon, Vikram and Vaishnav, Eeshit Dhaval and Lee, Byron and Costa, Tiago R. D. and Penad{\'e}s, Jos{\'e} R. and Peltz, Gary and Matias, Yossi and Manyika, James and Hassabis, Demis and Xu, Yunhan and Kohli, Pushmeet and Pawlosky, Annalisa and Karthikesalingam, Alan and Natarajan, Vivek},
  title   = {Accelerating Scientific Discovery with {Co-Scientist}},
  journal = {Nature},
  volume  = {655},
  number  = {8122},
  pages   = {487--496},
  year    = {2026},
  doi     = {10.1038/s41586-026-10644-y}
}

@article{yamada2025aiscientistv2,
  author  = {Yamada, Yutaro and Lange, Robert Tjarko and Lu, Cong and Hu, Shengran and Lu, Chris and Foerster, Jakob and Clune, Jeff and Ha, David},
  title   = {The {AI} {Scientist-v2}: Workshop-Level Automated Scientific Discovery via Agentic Tree Search},
  journal = {arXiv preprint arXiv:2504.08066},
  year    = {2025},
  doi     = {10.48550/arXiv.2504.08066}
}

@article{romeraparedes2024funsearch,
  author  = {Romera-Paredes, Bernardino and Barekatain, Mohammadamin and Novikov, Alexander and Balog, Matej and Kumar, M. Pawan and Dupont, Emilien and Ruiz, Francisco J. R. and Ellenberg, Jordan S. and Wang, Pengming and Fawzi, Omar and Kohli, Pushmeet and Fawzi, Alhussein},
  title   = {Mathematical Discoveries from Program Search with Large Language Models},
  journal = {Nature},
  volume  = {625},
  number  = {7995},
  pages   = {468--475},
  year    = {2024},
  doi     = {10.1038/s41586-023-06924-6}
}

@article{novikov2025alphaevolve,
  author  = {Novikov, Alexander and V{\~u}, Ng{\^a}n and Eisenberger, Marvin and Dupont, Emilien and Huang, Po-Sen and Wagner, Adam Zsolt and Shirobokov, Sergey and Kozlovskii, Borislav and Ruiz, Francisco J. R. and Mehrabian, Abbas and Kumar, M. Pawan and See, Abigail and Chaudhuri, Swarat and Holland, George and Davies, Alex and Nowozin, Sebastian and Kohli, Pushmeet and Balog, Matej},
  title   = {{AlphaEvolve}: A Coding Agent for Scientific and Algorithmic Discovery},
  journal = {arXiv preprint arXiv:2506.13131},
  year    = {2025},
  doi     = {10.48550/arXiv.2506.13131}
}

@article{jiang2025aide,
  author  = {Jiang, Zhengyao and Schmidt, Dominik and Srikanth, Dhruv and Xu, Dixing and Kaplan, Ian and Jacenko, Deniss and Wu, Yuxiang},
  title   = {{AIDE}: {AI}-Driven Exploration in the Space of Code},
  journal = {arXiv preprint arXiv:2502.13138},
  year    = {2025},
  doi     = {10.48550/arXiv.2502.13138}
}

@inproceedings{zelikman2024stop,
  author    = {Zelikman, Eric and Lorch, Eliana and Mackey, Lester and Kalai, Adam Tauman},
  title     = {Self-Taught Optimizer ({STOP}): Recursively Self-Improving Code Generation},
  booktitle = {Conference on Language Modeling},
  year      = {2024},
  url       = {https://openreview.net/forum?id=46Zgqo4QIU}
}

@inproceedings{chen2026mars,
  author    = {Chen, Jiefeng and Dalvi Mishra, Bhavana and Nam, Jaehyun and Meng, Rui and Pfister, Tomas and Yoon, Jinsung},
  title     = {{MARS}: Modular Agent with Reflective Search for Automated {AI} Research},
  booktitle = {International Conference on Machine Learning},
  year      = {2026},
  url       = {https://openreview.net/forum?id=qWE13uu99a}
}

@inproceedings{weng2026deepscientist,
  author    = {Weng, Yixuan and Zhu, Minjun and Xie, Qiujie and Sun, Qiyao and Lin, Zhen and Liu, Sifan and Zhang, Yue},
  title     = {{DeepScientist}: Advancing Frontier-Pushing Scientific Findings Progressively},
  booktitle = {International Conference on Learning Representations},
  pages     = {47981--48037},
  year      = {2026},
  url       = {https://openreview.net/forum?id=cZFgsLq8Gs}
}

@article{jin2026arbor,
  author  = {Jin, Jiajie and Hu, Yuyang and Qiu, Kai and Dai, Qi and Luo, Chong and Dong, Guanting and Li, Xiaoxi and Zhao, Tong and Ma, Xiaolong and Zhang, Gongrui and Wu, Zhirong and Liu, Bei and Yang, Zhengyuan and Li, Linjie and Wang, Lijuan and Qian, Hongjin and Zhu, Yutao and Dou, Zhicheng},
  title   = {Toward Generalist Autonomous Research via Hypothesis-Tree Refinement},
  journal = {arXiv preprint arXiv:2606.11926},
  year    = {2026},
  doi     = {10.48550/arXiv.2606.11926}
}

@article{min2026tracedance,
  title={TraceDance: An Automated System for Building Agent Behavior Benchmarks from Real-World Agent Deployment Traces},
  author={Min, Dehai and Zhang, Daoan and Zeng, Yiming and Zhang, Huayi and Chen, Ziyi and Zhang, Yan and Bai, Qinbo and Chao, Mengyuan and Ning, Jing and Hua, Qiyue and others},
  journal={arXiv preprint arXiv:2609.33295},
  year={2026}
}

@article{zhang2026veritas,
  title={Veritas: A Verifier Generation Harness for Agent Tasks},
  author={Zhang, Daoan and Bai, Qinbo and Min, Dehai and Mu, Xingyu and Chen, Ziyi and Yin, Jianing},
  journal={arXiv preprint arXiv:2611.13336},
  year={2026}
}

@inproceedings{min2026quco,
  title={Quco-rag: Quantifying uncertainty from the pre-training corpus for dynamic retrieval-augmented generation},
  author={Min, Dehai and Zhang, Kailin and Wu, Tongtong and Cheng, Lu},
  booktitle={Findings of the Association for Computational Linguistics: ACL 2026},
  pages={16482--16500},
  year={2026}
}

@article{tang2026meld,
  title={MELD: Recursive Self-Improvement via Hierarchical Coordination for Multi-Agent Scientific Discovery},
  author={Tang, Sizhe and Zhang, Zuyuan and Fang, Zeyu and Lan, Tian},
  journal={arXiv preprint arXiv:2610.24454},
  year={2026}
}

@article{tang2026beyond,
  title={Beyond Next-Screen Prediction: The Decision Value of GUI World Models},
  author={Tang, Sizhe and Zhou, Hanhan and Svajlenko, Jeffrey and Gangadharaiah, Rashmi},
  journal={arXiv preprint arXiv:2610.24372},
  year={2026}
}

@article{tang2026agent,
  title={Agent alpha: Tree search unifying generation, exploration and evaluation for computer-use agents},
  author={Tang, Sizhe and Chen, Rongqian and Lan, Tian},
  journal={arXiv preprint arXiv:2602.02995},
  year={2026}
}

@article{tang2026malinzero,
  title={Malinzero: Efficient low-dimensional search for mastering complex multi-agent planning},
  author={Tang, Sizhe and Chen, Jiayu and Lan, Tian},
  journal={Advances in Neural Information Processing Systems},
  volume={38},
  pages={75248--75278},
  year={2026}
}

@article{tang2026nonzero,
  title={Nonzero: Interaction-guided exploration for multi-agent monte carlo tree search},
  author={Tang, Sizhe and Zhang, Zuyuan and Imani, Mahdi and Lan, Tian},
  journal={arXiv preprint arXiv:2605.00751},
  year={2026}
}

\clearpage
\beginappendix

\providecommand{\method}{\textsc{Mesh}}

\section{Implementation Details}
\label{app:implementation}

This appendix completes Section~\ref{sec:method}: the validation applied to
revised beliefs, how a belief-directed execution is issued to the low-level
search, invalid executions, the provenance each node records, the ablation
arms, and the models. Notation is that of Section~\ref{sec:method}.

\subsection{Validation of revised beliefs}
\label{app:validation}

A revision returns a proposal for each of the $K$ slots, and each proposal is
checked before it is installed. The checks are syntactic and cheap, and a
proposal that fails one is discarded rather than repaired, so a slot keeps the
belief it already held:

\begin{enumerate}\itemsep2pt
\item \textbf{The target must exist.} $\tau$ must be the identifier of a node
      in $\mathcal{D}_t$. A belief naming a candidate that was never evaluated
      has no restart point.
\item \textbf{The hypothesis must be stated.} Both $m$ and $\delta$ must be
      non-empty: a belief has to say what it concludes from the evidence and
      what it will do about it.
\item \textbf{Dropping is explicit.} A proposal may instead mark its slot as
      dropped, which empties the slot, closes its open branch if it has one,
      and removes the slot from $\mathcal{A}_t$ until a later revision fills
      it. Its statistics are untouched, as in
      Section~\ref{sec:belief_experimentation}.
\end{enumerate}

Installing is in place: the slot's $(\tau,m,\delta,e)$ are overwritten and
$(N_k,S_k,\Sigma_k)$ are left as they are, so a refined belief continues the
record of the line of investigation it inherits. Each revision is also recorded
whole, with the proposal, the slots it formed, rewrote, or dropped, and the
agent's stated reason, so that the belief state at any execution can be
reconstructed from the log alone.

\subsection{Issuing a belief-directed execution}
\label{app:expand-at}

Action $0$ is the low-level search running unmodified: it selects the parent
and receives an empty directive. Action $k \ge 1$ has to expand a node the
low-level search did not choose, which \method does through the search's own
interfaces rather than around them. Given the target $\tau_k$, it

\begin{enumerate}\itemsep2pt
\item instantiates the per-node state the search maintains for $\tau_k$,
      creating it if $\tau_k$ has not been expanded before;
\item opens a trial on $\tau_k$ labeled with slot $k$;
\item runs $x_u \sim \Pi(\cdot \mid x_{\tau_k}, c, \delta_k)$ and evaluates it;
\item reports $(u, s_u)$ back to the search, which back-propagates the outcome.
\end{enumerate}

After step~4 the new node is an ordinary member of the search's own tree, so
the statistics the low-level search keeps stay valid over the whole run and
every candidate, whoever directed it, remains available for the search to
develop further. Subsequent executions of an open branch repeat the same
procedure from the branch's latest candidate under the slot's current
directive, carrying the candidate's diagnostic feedback, so the workers refine
one intervention rather than reimplement it. A revision during an open branch
therefore takes effect at the branch's next execution.

\subsection{Invalid executions and tie-breaking}
\label{app:edge-cases}

An invalid execution receives the task-defined score of
Section~\ref{sec:problem_formulation} and is recorded in $\mathcal{D}_t$ like
any other node, so it enters the revision context and the diagnostic feedback
it carries is what the rest of the branch addresses. It does not end a branch
early: the improvement condition of Section~\ref{sec:belief_experimentation}
requires a \emph{valid} candidate above $F_{\mathrm{open}}$, and an invalid
execution contributes nothing to $R(P)$, which is a maximum over the valid
members of $P$. A branch whose executions are all invalid therefore runs to
$L$ and is credited zero, the same outcome as a branch that ran and did not
improve.

A branch opened near the end of a run is bounded by the executions that
remain, so the last branch of a run may be shorter than $L$.

Ties in Eq.~(\ref{eq:belief_allocation}) are broken by slot index.

\subsection{Provenance}
\label{app:provenance}

Every node in $\mathcal{D}_t$ records the action that produced it, the slot if
that action was belief-directed, and the belief in force at the time, so an
outcome is always read against the prediction it tested. For every execution,
each run also logs the action set and the sampled values that produced the
choice. For every closed branch, it logs the slot, member nodes,
$F_{\mathrm{open}}$, $R(P)$, and stop reason, and for every revision, the full
record described above. All analyses in this paper are computed from these
logs.

\subsection{Ablation arms}
\label{app:ablation-impl}

The three arms of Section~\ref{sec:ablations} are configurations of the same
loop, so no arm runs a different code path:

\begin{center}
\small
\begin{tabular}{@{}lll@{}}
\toprule
Arm & Component removed & Change \\
\midrule
$-$Representation & mechanism and expected outcome (Section~\ref{sec:belief_representation}) & $m$ and $e$ carry no content \\
$-$Commitment     & bounded commitment (Section~\ref{sec:belief_experimentation}) & $L = 1$ \\
$-$Evolution      & belief revision (Section~\ref{sec:belief_evolution}) & no revision after execution 5 \\
\bottomrule
\end{tabular}
\end{center}

$-$Representation fills $m$ and $e$ with fixed placeholders, which pass the
validation of Section~\ref{app:validation}. The arm therefore differs from
\method in exactly one respect: no mechanism and no expected outcome enter the
revision context, while $(\tau,\delta)$, allocation, bounded commitment, and
credit are unchanged.

Each entry of Table~\ref{tab:ablation} is the best of three seeds, mapped to
$[0,1]$ by the range of its task. Battle of the Sexes payoffs are divided by 2,
a Colonel Blotto score $x$ becomes $(x+1)/2$, and accuracy is unchanged.

\subsection{Workers and models}
\label{app:workers}

$\Pi = (\pi_{\mathrm{sci}}, \pi_{\mathrm{impl}})$, the evaluator $\mathcal{E}$,
and the annotator that summarizes feedback are identical across all methods,
so only the controller differs. The high-level agent $\mathcal{U}$ that
performs revision is an additional call made once every $\nu$ executions and
is the only language-model call \method adds. Allocation makes no
language-model call: the belief state proposes and
Eq.~(\ref{eq:belief_allocation}) chooses, so a slot's record measures the
belief rather than a second model's preference for it.

\section{Benchmarks and Tasks}
\label{app:benchmarks}

The 19 tasks of Section~\ref{sec:experiment-setup} come from two benchmarks
that pose the same problem in different forms. Both supply an executable
artifact space and an evaluator, and every method is scored by the benchmark's
own evaluator.

\subsection{MLGym}
\label{app:mlgym}

MLGym \citep{nathani2025mlgym} packages machine-learning research tasks as
self-contained directories. Each configuration supplies a dataset, an
evaluation script that the agent may read but not modify, and a published
baseline score to beat, and a starter program is the root of the search tree.
The agent edits that program, and the evaluator then runs it and returns the
task's own metric together with diagnostic output. Scores are returned during the run,
so the reported quantity is the best score reached within the budget, the Best
Attempt metric of \citet{nathani2025mlgym}
(Section~\ref{sec:experiment-setup}).

The 11 configurations cover regression, vision, game theory, and reinforcement
learning. We group them by what the agent hands back, which determines the form
a candidate takes:

\begin{itemize}\itemsep2pt
\item \textbf{Prediction tasks} hand back a submission file of predictions on
      the test split. Metrics are the usual supervised ones.
\item \textbf{Game-theory tasks} hand back a Python strategy that is played
      repeatedly against a fixed opponent. The score is the mean payoff over
      the match, so the object being optimized is a policy rather than a model.
\item \textbf{Reinforcement-learning tasks} hand back trained model weights
      for a \texttt{gymnax} environment. The evaluator rolls the policy out and
      reports mean episode reward, so training cost is part of the task.
\end{itemize}

\begin{table}[ht]
\centering
\small
\caption{The 11 MLGym configurations, in the order of
Table~\ref{tab:mlgym-main-results}.}
\label{tab:mlgym-tasks}
\begin{tabular}{@{}llll@{}}
\toprule
Task (Table~\ref{tab:mlgym-main-results}) & MLGym configuration & Family & Metric \\
\midrule
House Prices        & \texttt{regressionKaggleHousePrice}   & prediction & $R^2$ $\uparrow$ \\
House Prices-L1     & \texttt{regressionKaggleHousePriceL1} & prediction & $R^2$ $\uparrow$ \\
CIFAR-10            & \texttt{imageClassificationCifar10}   & prediction & accuracy $\uparrow$ \\
CIFAR-10-L1         & \texttt{imageClassificationCifar10L1} & prediction & accuracy $\uparrow$ \\
Fashion-MNIST       & \texttt{imageClassificationFMnist}    & prediction & accuracy $\uparrow$ \\
Battle of the Sexes & \texttt{battleOfSexes}                & game       & mean payoff $\uparrow$ \\
Prisoner's Dilemma  & \texttt{prisonersDilemma}             & game       & mean payoff $\uparrow$ \\
Colonel Blotto      & \texttt{blotto}                       & game       & score $\uparrow$ \\
MountainCar         & \texttt{rlMountainCarContinuous}      & RL         & mean reward $\uparrow$ \\
Breakout            & \texttt{rlBreakoutMinAtar}            & RL         & mean reward $\uparrow$ \\
MetaMaze            & \texttt{rlMetaMazeMisc}               & RL         & mean reward $\uparrow$ \\
\bottomrule
\end{tabular}
\end{table}

\paragraph{Prediction tasks.}
\textbf{House Prices} is Kaggle's housing-price regression over tabular
property records, scored by $R^2$ on the test split. \textbf{CIFAR-10} and
\textbf{Fashion-MNIST} are ten-class image classification, scored by accuracy,
on natural color images and on grayscale clothing images respectively. The
three differ in what a candidate can usefully change: feature engineering and
model choice dominate on House Prices, architecture and training schedule on
the two image tasks.

\paragraph{Game-theory tasks.}
In \textbf{Battle of the Sexes} and \textbf{Prisoner's Dilemma} the agent
writes the row player's strategy for a repeated two-action game and is scored
by its mean payoff against a fixed opponent. In \textbf{Colonel Blotto} the
agent allocates a fixed number of soldiers across several battlefields each
round. A battlefield goes to whoever commits more soldiers to it, and the score
is the mean per-round outcome. These tasks admit no gradient signal at all: a
candidate is a decision rule, and the only evidence about it is the payoff it
earned and the opponent behavior visible in the match log.

\paragraph{Reinforcement-learning tasks.}
\textbf{MountainCar} is the continuous-action Mountain Car control problem: an
underpowered car must build momentum to reach a hilltop, and action magnitude
is penalized. \textbf{Breakout} is the MinAtar reduction of the Atari game, a
small discrete grid with the original's reward structure. \textbf{MetaMaze} is
navigation in a fixed grid-world maze whose goal location changes between
episodes, so the policy has to find the goal and return to it within each
episode rather than memorize one route. All three return mean episode reward
over the evaluator's rollouts.

\paragraph{The L1 configurations.}
The two L1 configurations share the dataset, the evaluator, and the published
baseline score of House Prices and CIFAR-10, and their search starts from a
weaker program, whose score is the Baseline of
Table~\ref{tab:mlgym-main-results}. Including both variants lets the same
dataset test a run from two starting points.

\subsection{MLE-bench}
\label{app:mlebench}

MLE-bench \citep{chan2024mlebench} turns Kaggle competitions into agent tasks.
Each competition supplies the original data with a private test split, a
constant sample submission, the competition's own metric, and the full
leaderboard. As on MLGym, a starter program is the root of the search tree, and
its score is the Baseline of Table~\ref{tab:mlebench-results}. The agent
produces a submission file, which the benchmark's official grader scores on
the private test split. The search itself never sees that split: it selects
among candidates using validation scores only, and the candidate with the best
validation score is the one submitted (Section~\ref{sec:experiment-setup}).

MLE-bench sorts its competitions into three complexity tiers by how much work a
solution takes. The seven tiered competitions used here span all three, and
spaceship-titanic comes from MLE-bench's development split.

\begin{table}[ht]
\centering
\small
\setlength{\tabcolsep}{4pt}%
\caption{The 8 MLE-bench competitions, in the order of
Table~\ref{tab:mlebench-results}. Tier is MLE-bench's complexity split (dev
marks its development split), and Teams the size of the competition's
leaderboard. Table~\ref{tab:mlebench-results} reports champs in LMAE
normalized so that the starter program scores 0 and the Kaggle winner 1.}
\label{tab:mle-tasks}
\resizebox{\textwidth}{!}{%
\begin{tabular}{@{}lllrl@{}}
\toprule
Competition (Table~\ref{tab:mlebench-results}) & Kaggle slug & Tier & Teams & Metric \\
\midrule
nomad2018         & \texttt{nomad2018-predict-transparent-conductors}     & low    & 879  & RMSLE $\downarrow$ \\
aptos2019         & \texttt{aptos2019-blindness-detection}                & low    & 2929 & QWK $\uparrow$ \\
jigsaw-toxic      & \texttt{jigsaw-toxic-comment-classification-challenge} & low    & 4539 & ROC AUC $\uparrow$ \\
plant-pathology   & \texttt{plant-pathology-2020-fgvc7}                   & low    & 1318 & ROC AUC $\uparrow$ \\
kuzushiji         & \texttt{kuzushiji-recognition}                        & medium & 294  & F1 $\uparrow$ \\
vesuvius          & \texttt{vesuvius-challenge-ink-detection}             & high   & 1250 & F$_{0.5}$ $\uparrow$ \\
champs            & \texttt{champs-scalar-coupling}                       & medium & 2739 & LMAE $\downarrow$ \\
spaceship-titanic & \texttt{spaceship-titanic}                            & dev    & 2288 & accuracy $\uparrow$ \\
\bottomrule
\end{tabular}%
}
\end{table}

\paragraph{Tabular and molecular prediction.}
\textbf{nomad2018} asks for the formation energy and bandgap of transparent
conductor candidates from their crystal structure, scored by the mean
column-wise root-mean-squared logarithmic error. \textbf{champs} asks for the
scalar coupling constant between listed pairs of atoms in a molecule, over
$4.19$M training pairs and $467{,}813$ test pairs, scored by the competition's
log mean absolute error. \textbf{spaceship-titanic} is binary classification on
$7{,}823$ tabular training rows and $870$ test rows, scored by accuracy.

\paragraph{Text.}
\textbf{jigsaw-toxic} is multi-label toxicity classification over $159{,}571$
training and $153{,}164$ test comments, scored by the mean of the per-label ROC
AUC. It is the only text task in the set, and its leaderboard is the largest
of the eight.

\paragraph{Images.}
\textbf{aptos2019} grades diabetic retinopathy over $3{,}295$ training and
$367$ test retinal photographs, scored by quadratic-weighted Cohen's kappa.
\textbf{plant-pathology} classifies apple-leaf disease over $1{,}638$ training
and $183$ test images, scored by the mean column-wise ROC AUC.

\paragraph{Detection and segmentation.}
\textbf{kuzushiji} requires finding \emph{and} classifying every cursive
Japanese character on a scanned book page: $3{,}244$ training pages and $361$
test pages at roughly $2404 \times 3874$ pixels, with $613{,}505$ labeled
character boxes over $4{,}113$ classes. Its modified F1 counts a detection as
correct only when the predicted point falls inside the ground-truth box
\emph{and} the label matches exactly, so localization and classification must
both succeed. \textbf{vesuvius} is per-pixel ink segmentation on carbonized
Herculaneum papyrus: each fragment is a three-dimensional X-ray surface volume
of 65 grayscale slices, with two labeled fragments (up to
$9506 \times 14830$ pixels) and one held out, and the output is a
run-length-encoded binary ink mask scored by F$_{0.5}$. In both, a submission
is the output of a multi-stage pipeline, so every stage has to run before any
score exists.

\section{Worked Examples}
\label{app:examples}

The examples below are taken from \method runs, and each shows one mechanism
of Section~\ref{sec:method}. In the first, a crash is addressed by the rest of
its branch (Section~\ref{sec:belief_representation}). In the second, a failed
first execution is refined within its branch into a new incumbent
(Section~\ref{sec:belief_experimentation}). In the third, one revision
settles two slots from the shared history (Section~\ref{sec:belief_evolution}).
Quotations are verbatim from the run's revision records and candidate code,
node identifiers are the ones written in the run, and slot \texttt{b}$k$ is
slot $k$ of Section~\ref{sec:belief_representation}.

\subsection{A crash, addressed by the rest of the branch}
\label{app:ex-crash}

\textbf{CIFAR-10.} Slot \texttt{b1} opened a branch at the incumbent
$F_{\mathrm{open}} = 0.5412$. Its first execution, \texttt{n000005}, imported a
vision library to obtain a pretrained backbone, and the candidate's own comment
recorded the assumption it was making:

\begin{quote}\small\raggedright
\texttt{\# Import torchvision here (part of PyTorch ecosystem available in the
environment)}
\end{quote}

The execution exited with a non-zero status and was therefore invalid. Under
$L=1$ the branch would have closed here, the slot would have been charged one
unpaid execution, and the intervention would have been indexed as a failure.
Instead the branch remained open, and the revision that followed identified the
cause:

\begin{quote}\small
\texttt{n000005}'s import bug and \texttt{n000002}/\texttt{n000003} timeouts
showed torchvision and heavy schedules are unreliable; \texttt{n000001} is the
best valid restart point.
\end{quote}

The branch's second execution, \texttt{n000006}, ran from \texttt{n000005}
under the slot's revised directive and replaced the dependency:

\begin{quote}\small\raggedright
\texttt{\# Note: removed dependency on torchvision.models to use a lightweight
in-file ResNet}
\end{quote}

It scored $0.7276$, crossing $F_{\mathrm{open}}$ by $R(P) = 0.1864$, the largest
single improvement of that run. The hypothesis was never at fault. Only its
first implementation was, and bounded commitment is what kept the distinction
available.

\subsection{A failed first execution, refined within the branch}
\label{app:ex-refine}

\textbf{kuzushiji.} Slot \texttt{b1} held a detection-side hypothesis and
opened a branch at $F_{\mathrm{open}} = 0.0379$. Its first execution,
\texttt{n000003}, scored $0.0158$, well below $F_{\mathrm{open}}$, and the
revision that read it narrowed the hypothesis rather than abandoning it:

\begin{quote}\small
\texttt{n000003} gives new evidence that detection-side adaptive-threshold
changes hurt, refining \texttt{b1} away from a repeat of that failure.
\end{quote}

The branch's second execution ran under that refined directive from
\texttt{n000003} itself and produced \texttt{n000004} at $0.1188$, crossing
$F_{\mathrm{open}}$ by $R(P) = 0.0809$ and more than tripling the incumbent.
The next revision recorded the relation between the two executions explicitly:

\begin{quote}\small
\texttt{n000003} is a confirmed dead-end regression already superseded by its
own fix \texttt{n000004}.
\end{quote}

and the one after it read the result back against the hypothesis that had
motivated the branch:

\begin{quote}\small
\texttt{b1}'s delayed\_success on \texttt{n000004} confirms detection fix is
real and dominant.
\end{quote}

The losing execution was not noise to be discarded: it located the part of the
intervention that was wrong, and the same branch supplied the fix.

\subsection{Joint revision: evidence crossing slots}
\label{app:ex-joint}

\textbf{aptos2019.} \texttt{n000009} was produced by delegation: the low-level
search chose the parent and no belief directed it. The revision that read it
used it to settle a question about a different slot, one whose directive had
not yet been executed at all:

\begin{quote}\small
\texttt{n000009} effectively refutes \texttt{b1}'s untested finer-grid
hypothesis by already testing it (near-duplicate) with only $+0.0014$ gain;
three consecutive model-tuning failures (\texttt{n000006}--\texttt{n000008})
confirm \texttt{b2} must pivot fully to feature selection, not model config.
\end{quote}

One revision settles two slots from one shared history. It refutes \texttt{b1}
with an execution that no belief directed, before \texttt{b1} had spent any
budget of its own, so the evidence lies outside \texttt{b1}'s own record, and it
confirms \texttt{b2} on a course that \texttt{b2}'s own failures had set.

\end{document}